\documentclass[10pt,a4paper,twocolumn,fleqn]{article}

\usepackage[T1]{fontenc}
\usepackage[utf8]{inputenc}
\usepackage{amsmath}
\usepackage{newtxtext,newtxmath}   
\usepackage[a4paper,top=2.2cm,bottom=2.4cm,left=1.8cm,right=1.8cm,columnsep=0.65cm]{geometry}
\usepackage[authoryear,round]{natbib}
\usepackage{booktabs}
\usepackage{multirow}
\usepackage{graphicx}
\usepackage{subcaption}
\usepackage{adjustbox}
\usepackage[font=small,labelfont=bf]{caption}
\usepackage{xcolor}
\usepackage{authblk}
\usepackage{microtype}
\usepackage{fancyhdr}

\usepackage{stfloats} 
\usepackage{placeins} 

\usepackage[colorlinks=true,linkcolor=blue!60!black,citecolor=blue!60!black,urlcolor=blue!60!black]{hyperref}

\title{\Large\bfseries Human-like Color Discrimination in Vision-Language Models: Hue–Chroma Asymmetries, Color-Space Dependence, and Scaling}

\author[1,*]{Pablo Hernández-Cámara}
\author[2]{Emma Amorós-Belda}
\author[1,3,4]{Raúl Santos-Rodriguez}
\author[5,6]{Alexandra Gomez-Villa}
\author[1]{Jesus Malo}
\author[1]{Valero Laparra}

\affil[1]{Image Processing Lab, Universitat de València, Spain}
\affil[2]{Intelligent Data Analysis Laboratory, Universitat de València, Spain}
\affil[3]{ValER, Valencian Foundation for Excellence in Research, Valencia, Spain}
\affil[4]{University of Bristol, Bristol, United Kingdom}
\affil[5]{Computer Vision Center, Barcelona, Spain}
\affil[6]{Computer Sciences Department, Universitat Autònoma de Barcelona, Spain}

\date{}

\begin{document}

\twocolumn[
\begin{@twocolumnfalse}
\maketitle
\thispagestyle{fancy}
\vspace{-1.5em}
\begin{abstract}
\noindent Vision-language models (VLMs) are increasingly deployed in visually demanding tasks, yet whether their chromatic sensitivity follows the structured, non-uniform pattern characteristic of human color discrimination remains untested. We applied a psychophysical odd-one-out paradigm, using the stimuli and threshold criterion of a controlled human study of DKL color-space discrimination, to measure hue and chroma thresholds for two-dimensional uniform discs and rendered matte three-dimensional objects across four quadrants of DKL color space. Twenty-two VLM configurations from four model families (Qwen3.5, InternVL3.5, Gemma 4, Gemini 3.1 Flash Lite), spanning 0.8–38B parameters for the open-weight models, were evaluated with the same stimuli, odd-one-out task, psychometric fitting procedure, and threshold criterion as the original human study, enabling a direct quantitative comparison.

VLMs reproduced the principal qualitative signatures of human chromatic discrimination: hue thresholds were consistently lower than chroma thresholds, the chroma-to-hue asymmetry was largest for bluish and orangish colors, and disc thresholds were lower than those for three-dimensional objects. Thresholds decreased with model size, more steeply for hue than for chroma. The largest models matched or exceeded human sensitivity for several two-dimensional disc conditions, but for three-dimensional objects no model reached human sensitivity overall.

These results show that a psychophysical protocol developed for human vision can reveal structured, quantitatively interpretable chromatic discrimination behaviour in VLMs, which improves with model scale but remains less sensitive than human vision for three-dimensional objects.

\vspace{0.6em}
\end{abstract}
\vspace{1.2em}
\end{@twocolumnfalse}
]

{\renewcommand{\thefootnote}{}\footnotetext{$^{*}$Corresponding author: Pablo Hernández-Cámara (\href{mailto:pablo.hernandez-camara@uv.es}{pablo.hernandez-camara@uv.es}), ORCID \href{https://orcid.org/0000-0003-2957-844X}{0000-0003-2957-844X}.}}

\section{Introduction}

\begin{sloppypar}
Human color discrimination is far from uniform. MacAdam showed that just-noticeable chromatic differences trace out ellipses whose size and orientation vary systematically across the CIE chromaticity diagram \citep{macadam1942visual}, and later work established the "super-importance of hue": for every just-noticeable difference in chroma, observers resolve roughly twice as many just-noticeable differences in hue \citep{judd1968ideal2}. This hue-superiority effect is well replicated in postreceptoral color spaces such as DKL \citep{krauskopf1992detection, danilova2016superior}, and thresholds further depend on region of color space, with orangish and bluish hues showing smaller hue-to-chroma ratios than purplish and greenish ones, tracking the abundance of natural object reflectances in the "warm" region of color space \citep{olkkonen2008color, hansen2008chromatic, giesel2009discrimination}. Analyses of fifteen image and reflectance databases support this link more directly: orange hues dominate the chromatic samples while purple hues are rare, and convolutional networks trained on natural images, but not on hue-inverted ones, reproduce the human hue-superiority asymmetry \citep{hedjar2026environmental}. Recent work extending this paradigm from flat discs to rendered 3D objects shows this structure persists once natural shading-driven chroma and luminance variation is introduced: hue thresholds are unaffected by an object's shading profile while chroma thresholds rise, consistent with discrimination being tuned to the color statistics of the environment \citep{hedjar2025importance}.
\end{sloppypar}

Vision-language models (VLMs) are now deployed in tasks where this kind of fine chromatic sensitivity plausibly matters. Examples include tasks such as matching a product to a reference swatch, flagging discoloration in quality control or describing a lesion in a medical photograph. However, no existing evaluation asks how finely a VLM can discriminate color in a way comparable to a human just-noticeable difference. Color-focused VLM benchmarks such as ColorBench or Colorswap \citep{liang2026colorbench, burapacheep2024colorswap} instead pose color judgments as closed-set, multiple-choice tasks, which constrain responses to predefined categories and are suited to measuring categorical color competence rather than continuous discrimination sensitivity: two colors can receive the same label while lying on opposite sides of a genuine discrimination boundary, or different labels while being nearly indistinguishable, so multiple-choice accuracy is neither necessary nor sufficient evidence about a model's underlying discrimination ability. \cite{hyeonwoo2025eye} probed color sensitivity more directly, asking VLMs whether a red, green or blue reference and a target color from an HSV wheel were the same, and mapping the probability of a ``yes'' answer; models were least sensitive around green, a pattern the authors traced to the vision encoder. However, the models were first fine-tuned on the task format, sensitivity was read from token probabilities rather than from forced-choice thresholds, and colors were sampled in device RGB without human data on the same stimuli, so these maps cannot be compared directly with human just-noticeable differences.

Closer to the present work, a few studies have asked how well vision models align with human color vision, mostly by reading out internal representations. \cite{ehab2026vision} compared the latent geometry of more than fifty pretrained vision encoders to human discrimination regions derived from CIEDE2000, and found weak alignment (best mIoU $\approx$ 0.22) with no benefit of scale. In contrast, \cite{hedjar2026environmental} estimated hue and chroma thresholds around orange and purple references from frozen ResNet50 features, using a linear readout trained on uniformly sampled colors. The networks reproduced the human asymmetry, and training on hue-inverted images reversed it. Such readout-based measures nonetheless depend on experimenter-chosen layers, distance metrics and arbitrary thresholds, which can reshape the resulting sensitivity \citep{vila2025turing}. \cite{heidari2026human} instead evaluated a pixel-wise DNN on the same object-selection task given to human observers in virtual reality, and found that it reproduced the structure of human color constancy across cue manipulations. That work concerned constancy, however, not discrimination thresholds, and used a single purpose-trained network rather than general-purpose VLMs. Behavioral approaches have also begun to treat multimodal models as observers. For example, \cite{hernandez2026contrast} fitted psychometric functions to model responses to extract contrast sensitivity functions, and found that none fully matched the human CSF. This behavioral paradigm has not yet been combined with a systematic sweep across model sizes within families — the natural next step, given that scale effects were central to the null results reported for internal-representation methods. Most recently, \cite{park2026inherit} applied this behavioral logic to color. They tested Gemini 3 Flash and Qwen3-VL-8B on odd-one-out and two-alternative tasks with uniform color patches. Their psychometric fits were better explained by the perceptual CIEDE2000 metric than by distances in the models' sRGB input space, and layerwise probing located this perceptual structure in deeper layers rather than at the input projection. Their question is which color-difference metric best describes VLM sensitivity: they do not separate hue from chroma, compare against human thresholds measured on the same stimuli, or vary model scale.

Taken together, no existing study (i) measures VLM hue and chroma discrimination thresholds with a behavioral psychophysical protocol whose criterion matches that of a human study, across the full range of model scales within families, (ii) tests whether the specific structure of human chromatic non-uniformity, such as hue-superiority, quadrant-dependent chroma-to-hue ratios, and elevated chroma (but not hue) thresholds for shaded 3D objects relative to flat discs \citep{hedjar2025importance}, is reproduced by VLMs behaviorally, or (iii) does so using the same stimuli employed in a controlled, peer-reviewed human study, enabling a matched comparison rather than a re-derived stimulus set, a limitation shared by both the encoder-probing and CSF testing literatures above.

We address this gap using the four-alternative-forced-choice (4AFC) odd-one-out paradigm of \cite{hedjar2025importance}. This task was designed to compare hue and chroma discrimination thresholds for uniform 2D discs against realistically shaded 3D rendered objects across four quadrants of DKL color space \citep{derrington1984chromatic}. We used this same 4AFC behavioral evaluation protocol for VLMs, applied to three open model families (Qwen3.5 \citep{qwen35_2026}, InternVL3.5 \citep{internvl35_2025}, and Gemma 4 \citep{gemma4_2026}) across every available scale from 0.8B to 38B parameters, plus a closed model (Gemini 3.1 Flash Lite \citep{gemini31flashlite_2026}). In summary, our contributions are:

\begin{itemize}
    \item The first psychophysically grounded protocol for chromatic hue and chroma discrimination in VLMs, extending the model-as-observer paradigm, that requires no access to internal representations or assumptions.
    
    \item Use of the original rendered stimuli from a peer-reviewed human study, with the authors' permission, enabling a same-stimulus human–model comparison.

    \item Results across three open-weight families at every publicly released scale from 0.8B to 38B, plus one closed model, including a subset with a fixed vision encoder and a comparison of pretrained, instruction-tuned and MPO checkpoints at fixed scale.

    \item Evidence that VLMs qualitatively reproduce hallmark signatures of human discrimination: hue thresholds below chroma thresholds, human-like quadrant asymmetries, and lower thresholds for discs than 3D objects.

    \item A scaling relationship: discrimination thresholds decrease systematically with model size, more steeply for hue than for chroma, reaching or exceeding the human mean for several disc conditions but not for shaded 3D objects.
\end{itemize}

\section{Methods}
\label{sec:methods}

\subsection{Stimuli}

All stimuli are those of the human study of \cite{hedjar2025importance, hedjar2025dataset}, obtained from the original authors with permission together with the observers' threshold data (Section~\ref{sec:human_data}). Stimuli were defined in DKL color space \citep{derrington1984chromatic}, scaled following \cite{hansen2013higher} so that detection thresholds at the adaptation point were approximately symmetric across axes. Four reference chromaticities bisected the four quadrants of the isoluminant plane (purplish (Q1), bluish (Q2), greenish (Q3), and orangish (Q4)), each lying 24.8 detection-threshold units from the adaptation point (monitor midgray). For each reference, stimuli were rendered at 15 predefined linearly spaced steps along the positive and negative chroma directions and along the tangential (clockwise and counterclockwise) hue directions, spanning up to 12.4 threshold units from the reference.

There are two stimulus types. On the one hand, \textit{blobs} are matte, three-dimensional objects rendered with Mitsuba \citep{jakob2010mitsuba} using the Ward BRDF model \citep{ward1992measuring, geisler2010new} with specularity set to zero, placed inside a rendered gray room and illuminated by an overhead collimated beam. Natural shading introduces within-object variation in chroma and luminance, while hue remains approximately constant across each object's surface. We used the original renders, where for each condition (quadrant $\times$ color dimension $\times$ step), 16 pre-rendered scenes were available, varying the 3D rotation and mesh instance of each object.

On the other hand, \textit{discs} are uniformly colored, flat 2D discs of 100 pixels in diameter on a uniform midgray $1000\times500$-pixel canvas. Their colors are those of the human disc experiment, where each disc was set to the RGB value used as the diffuse color of the corresponding blob. We computed these values from the Hedjar et al. \citep{hedjar2025importance} study's own definitions.

In both stimulus types, four stimuli are arranged in a $2\times2$ configuration, and one of them (the odd-one-out) is shifted in hue or chroma relative to the other three. The full stimulus-generation pipeline and rendering parameters are fully described in \cite{hedjar2025importance}.

\subsection{Human reference data}
\label{sec:human_data}

The human reference consists of the individual discrimination thresholds of the 12 observers of \cite{hedjar2025importance}, provided by the authors \cite{hedjar2025dataset}: one threshold per observer, stimulus type, quadrant, color dimension and direction, in DT units. In the study, observers sat 60~cm from a calibrated, gamma-corrected monitor (about 41 pixels per degree), on which discs and blobs had a diameter of about 2.5\textdegree.

These data show the pattern that the model results are compared against. Hue thresholds were lower than chroma thresholds in every quadrant and for both stimulus types (pooled means 2.86 and 4.81~DT units). Hue thresholds were the same for blobs and discs (2.86 in both cases), whereas chroma thresholds were higher for blobs than for discs (5.16 vs.\ 4.45, a factor of 1.16), so the shading of the 3D objects affected chroma but not hue discrimination. Thresholds also depended on the quadrant: hue thresholds were smallest for orangish (Q4: 1.92 for discs, 1.97 for blobs) and largest for purplish references (Q1: 4.06 and 4.09). The chroma-to-hue ratio was therefore largest in the bluish and orangish quadrants (Q2: 2.17 for discs, 2.49 for blobs, and Q4: 1.79 and 1.92) and smallest in the purplish and greenish ones (Q1: 1.19 and 1.43, and Q3: 1.40 and 1.68). Pooled across conditions, discs gave 3.66 and blobs 4.01~DT units. Table~\ref{tab:human} lists all human discrimination thresholds and ratio values.

\begin{table*}[h]
\centering
\footnotesize
\setlength{\tabcolsep}{4pt}
\caption{\textbf{Human discrimination thresholds:} DT units, mean $\pm$ SEM across the 12 observers of \cite{hedjar2025importance} and chroma-to-hue ratios.}
\label{tab:human}
\begin{tabular}{llcccc}
\toprule
Stimulus & & Q1 purplish & Q2 bluish & Q3 greenish & Q4 orangish \\
\midrule
\multirow{3}{*}{Discs} & Hue & $4.06 \pm 0.22$ & $2.46 \pm 0.15$ & $3.00 \pm 0.19$ & $1.92 \pm 0.13$ \\
 & Chroma & $4.83 \pm 0.21$ & $5.34 \pm 0.34$ & $4.21 \pm 0.28$ & $3.44 \pm 0.15$ \\
 & Chroma\,:\,hue & 1.19 & 2.17 & 1.40 & 1.79 \\
\midrule
\multirow{3}{*}{Blobs} & Hue & $4.09 \pm 0.18$ & $2.44 \pm 0.16$ & $2.94 \pm 0.22$ & $1.97 \pm 0.10$ \\
 & Chroma & $5.85 \pm 0.25$ & $6.07 \pm 0.32$ & $4.95 \pm 0.33$ & $3.77 \pm 0.16$ \\
 & Chroma\,:\,hue & 1.43 & 2.49 & 1.68 & 1.92 \\
\bottomrule
\end{tabular}
\end{table*}

\subsection{Models}
\label{sec:models}

\begin{sloppypar}
We evaluated 22 model configurations spanning three open-weight families (Qwen3.5 \citep{qwen35_2026}, InternVL3.5 \citep{internvl35_2025}, and Gemma 4 \citep{gemma4_2026}) at every publicly released parameter scale between approximately 0.8B and 38B, plus the closed model Gemini 3.1 Flash Lite \citep{gemini31flashlite_2026}. For one intermediate InternVL3.5 scale, we additionally compared Pretrained, Instruct, and MPO checkpoints, allowing post-training effects to be separated from scale effects while holding architecture and vision encoder constant. Table~\ref{tab:models} lists each model's total and active parameter count (the latter differing from the former for mixture-of-experts variants) and vision-encoder identity and parameter count where publicly available. Open-weight models were loaded from Hugging Face checkpoints and run locally, while Gemini 3.1 Flash Lite was accessed via the Google AI API.
\end{sloppypar}

All models were queried zero-shot, with the task prompt (Appendix A) as the only user message (a control with alternative prompts is reported in Appendix~\ref{app:prompt_sensitivity}). We used stochastic decoding with the sampling parameters recommended by each model's developers (temperature, top-$k$ and top-$p$ sampling). The exact settings for each family are listed in Appendix~\ref{app:decoding}. We chose the recommended settings rather than a single common configuration because they define the regime in which each model is intended to be used. Sampling also plays a methodological role. Each stimulus image is presented many times (Section~\ref{sec:protocol}), and the trial-to-trial variability captured by the psychometric function comes from the model's own output distribution.

\begin{table*}[t]
\footnotesize
\setlength{\tabcolsep}{4pt}
\caption{\textbf{Models evaluated.} Total: total parameter count. Active: active parameters per forward pass, different just for mixture-of-experts (MoE) models. Encoder: vision-encoder identity and parameter count, where publicly documented (\textit{Unified} indicates a unified architecture with no separate vision encoder). Identifier: Hugging Face identifiers for all open-weight models (Gemini 3.1 Flash Lite was accessed via the Google AI API).}
\label{tab:models}
\centering
\begin{tabular}{llrrrlll}
\toprule
Family & Model & Total (B) & Active (B) & Encoder & Enc.\ (B) & Identifier \\
\midrule
Gemini
 & Gemini 3.1 Flash Lite & --- & --- & --- & --- &  --- \\
\midrule
\multirow{5}{*}{Gemma 4}
 & Gemma4-E2B-it       & 2.3  & 2.3  & ViT-150M     & 0.15 & \texttt{google/gemma-4-E2B-it} \\
 & Gemma4-E4B-it       & 4.5  & 4.5  & ViT-150M     & 0.15 & \texttt{google/gemma-4-E4B-it} \\
 & Gemma4-12B-it       & 12.0 & 12.0 & \textit{Unified}  & \textit{Unified}  &  \texttt{google/gemma-4-12B-it} \\
 & Gemma4-26B-A4B-it   & 25.2 & 4.0  & ViT-550M     & 0.55 &  \texttt{google/gemma-4-26B-A4B-it} \\
 & Gemma4-31B-it       & 30.7 & 30.7 & ViT-550M     & 0.55 &  \texttt{google/gemma-4-31B-it} \\
\midrule
\multirow{10}{*}{InternVL3.5}
 & InternVL3.5-1B      & 1.1  & 1.1  & InternViT-300M  & 0.30 &  \texttt{OpenGVLab/InternVL3\_5-1B} \\
 & InternVL3.5-2B      & 2.3  & 2.3  & InternViT-300M  & 0.30 &  \texttt{OpenGVLab/InternVL3\_5-2B} \\
 & InternVL3.5-4B      & 4.7  & 4.7  & InternViT-300M  & 0.30 &  \texttt{OpenGVLab/InternVL3\_5-4B} \\
 & InternVL3.5-8B      & 8.5  & 8.5  & InternViT-300M  & 0.30 &  \texttt{OpenGVLab/InternVL3\_5-8B} \\
 & InternVL3.5-14B     & 15.1 & 15.1 & InternViT-300M  & 0.30 &  \texttt{OpenGVLab/InternVL3\_5-14B} \\
 & ~~~+ Pretrained     & 15.1 & 15.1 & InternViT-300M  & 0.30 &  \texttt{OpenGVLab/InternVL3\_5-14B-Pretrained} \\
 & ~~~+ Instruct       & 15.1 & 15.1 & InternViT-300M  & 0.30 &  \texttt{OpenGVLab/InternVL3\_5-14B-Instruct} \\
 & ~~~+ MPO            & 15.1 & 15.1 & InternViT-300M  & 0.30 &  \texttt{OpenGVLab/InternVL3\_5-14B-MPO} \\
 & InternVL3.5-30B-A3B  & 30.5 & 3.0  & InternViT-300M  & 0.30 &  \texttt{OpenGVLab/InternVL3\_5-30B-A3B} \\
 & InternVL3.5-38B     & 38.4 & 38.4 & InternViT-5.5B & 5.50 &  \texttt{OpenGVLab/InternVL3\_5-38B} \\
\midrule
\multirow{6}{*}{Qwen3.5}
 & Qwen3.5-0.8B        & 0.9  & 0.9  & Qwen3.5-VL ViT  & 0.10 & \texttt{Qwen/Qwen3.5-0.8B} \\
 & Qwen3.5-2B          & 2.3  & 2.3  & Qwen3.5-VL ViT  & 0.33 &  \texttt{Qwen/Qwen3.5-2B} \\
 & Qwen3.5-4B          & 4.7  & 4.7  & Qwen3.5-VL ViT  & 0.33 &  \texttt{Qwen/Qwen3.5-4B} \\
 & Qwen3.5-9B          & 9.7  & 9.7  & Qwen3.5-VL ViT  & 0.45 &  \texttt{Qwen/Qwen3.5-9B} \\
 & Qwen3.5-27B         & 27.8 & 27.8 & Qwen3.5-VL ViT  & 0.45 &  \texttt{Qwen/Qwen3.5-27B} \\
 & Qwen3.5-35B-A3B & 36.0 & 3.0 & Qwen3.5-VL ViT & 0.45 &  \texttt{Qwen/Qwen3.5-35B-A3B} \\
\bottomrule
\end{tabular}
\end{table*}

\subsection{Task protocol}
\label{sec:protocol}

Each trial reproduced the 4AFC odd-one-out task of \cite{hedjar2025importance}. The model was shown a single scene image (four discs or four blobs arranged in a 2$\times$2 grid), given as an RGB image of $1000\times500$ pixels, the same pixel size as shown to the human observers and with the same RGB values that drove their monitor. Following the prompt, it was instructed to identify which of the four stimuli differed from the others in color, ignoring any differences in shape, size or position. Models were asked to answer with a JSON object containing the position of the odd-one-out (top-left, top-right, bottom-left or bottom-right) and a brief free-text justification. The complete prompts are reproduced in Appendix~\ref{app:prompt}. Responses were parsed automatically and scored as correct or incorrect based on the selected position.

For each quadrant (4), color dimension (2) and stimulus type (2), we presented the models the 31 stimulus levels: 15 steps in each direction plus the zero-difference level shared by both directions. Each level was presented 100 times, giving $4 \times 2 \times 2 \times 31 \times 100 = 49{,}600$ trials per model and about 1.1 million trials across the 22 configurations. On each trial, the position of the odd-one-out was drawn uniformly from the four locations, and for blobs, the 3D shape/rotation instance was also drawn at random.

\subsection{Psychometric fitting}

For each model, we fitted one psychometric function per condition (quadrant $\times$ color dimension $\times$ direction $\times$ stimulus type), relating proportion correct across the 100 trials to step size using \textit{psignifit} \citep{zito2025psignifit, schutt2016painfree}, the same toolbox used in the human study. The lower asymptote was fixed at 0.25 (chance for 4AFC) and the upper asymptote at 1.0 (100\% odd-one-out accuracy). Discrimination thresholds were defined at 62.5\% correct, i.e. halfway between chance and ceiling, identical to the criterion used in \cite{hedjar2025importance}, so that model and human thresholds are directly comparable in units of DKL detection-threshold steps. Following the original study, thresholds were then averaged across directions, yielding one threshold estimate per (model, quadrant, color dimension, stimulus type) combination.

To quantify uncertainty on each threshold estimate, we used a nonparametric bootstrap: for each condition, we resampled the 100 trials at each step with replacement, refitted the psychometric function, and extracted the threshold, repeating this 100 times. They were then averaged so that the bootstrap distribution reflects uncertainty in the final thresholds. We report the mean and 95\% percentile confidence interval of this distribution throughout. Bootstrap CIs serve as an error estimate to compare with the standard error of the mean across the 12 observers in \cite{hedjar2025importance}, and they are used for visualization and for all pairwise threshold comparisons.

\subsection{Scaling and post-training analysis}

To characterize how discrimination thresholds vary with model capacity, we regressed $\log(\text{threshold})$ against two candidate predictors: total parameter count, and vision-encoder parameter count. Regressions were performed both across the full model set and within individual families. The InternVL3.5 is of particular interest because the vision encoder is held constant across six of the seven sampled scales, and therefore any monotonic trend in threshold within these subsets can be attributed primarily to the language-model component rather than to differences in visual encoding capacity. For the post-training comparison, we used different training stages (Pretrained vs.\ Instruct vs.\ MPO at fixed scale and architecture) and we report thresholds directly without regression, since the three checkpoints are not ordered on any continuous capacity axis.

\section{Results}
\label{sec:results}
 
\subsection{VLMs reproduce the qualitative structure of human color discrimination}

We first asked whether VLMs reproduce the main qualitative signatures of human chromatic discrimination: hue thresholds lower than chroma thresholds, disc thresholds lower than blob thresholds and quadrant dependence.

\subsubsection*{Chroma-to-hue and disc-to-blob thresholds relation}

Across all models and in almost all the stimulus conditions, hue thresholds were consistently lower than chroma thresholds, and disc thresholds were consistently lower than blob thresholds, whereas in humans this disc-smaller threshold result is confined to chroma \citep{hedjar2025importance}.

\begin{figure*}[h!]
    \centering
    \includegraphics[width=0.95\textwidth]{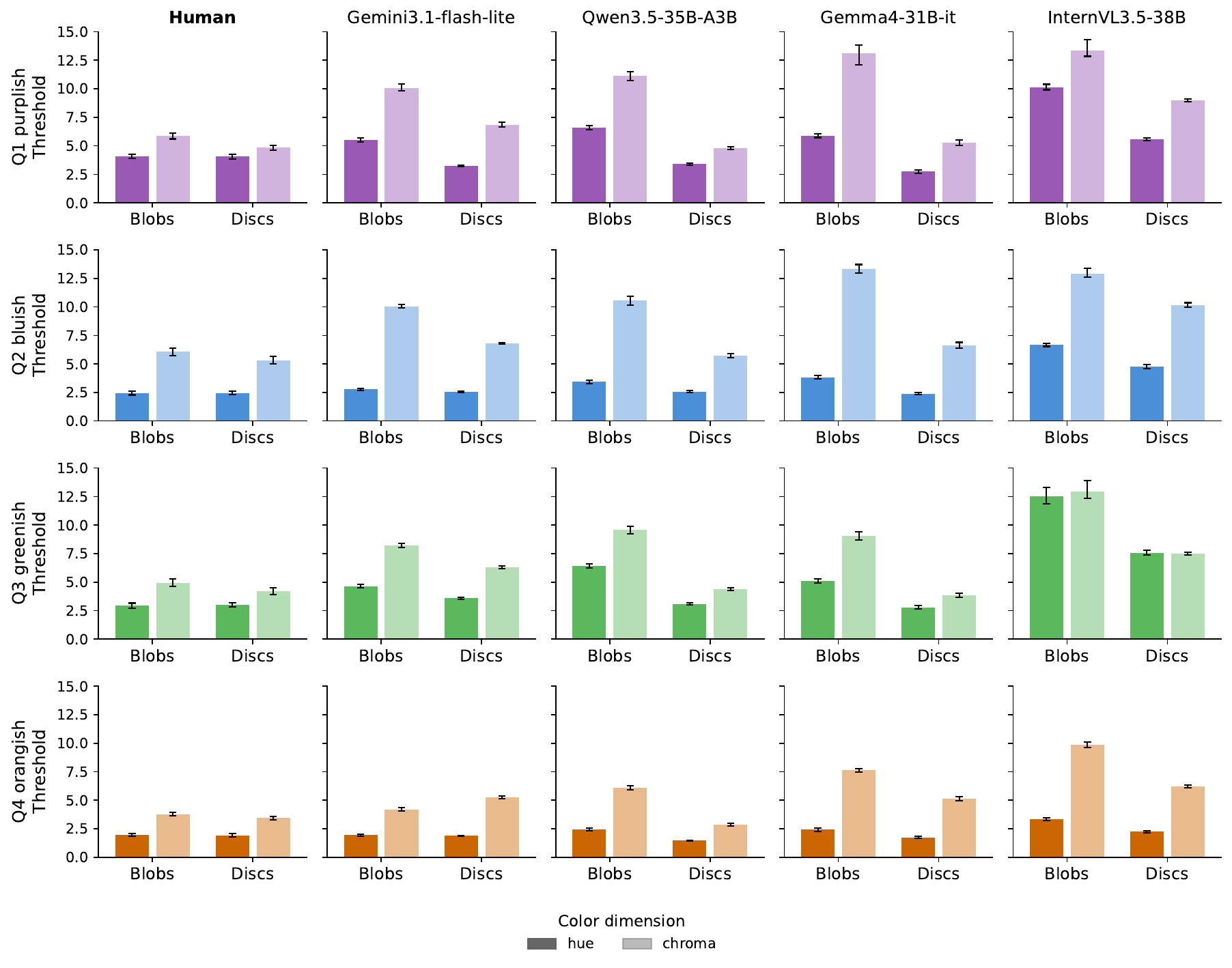}
    \caption{\textbf{Human-like structure of color-discrimination thresholds.} Thresholds for hue (dark bars) and chroma (light bars) discrimination for three-dimensional blobs and two-dimensional discs. Columns show the human observers and Gemini 3.1 Flash Lite together with the largest open-weight model in each family (Qwen3.5-35B, Gemma4-31B, InternVL3.5-38B); rows show the four DKL quadrants. All panels share the same vertical axis, so thresholds can be compared directly along each row. Lower thresholds indicate greater sensitivity. Error bars show the standard error across observers for humans and 95\% bootstrap confidence intervals for models. As in humans, hue thresholds are lower than chroma thresholds in all models, and thresholds are lower for discs than for blobs; in humans, however, this disc advantage is confined to chroma, whereas in the models it affects both dimensions. Human values reproduced from \cite{hedjar2025importance} with permission.}
    \label{fig:human_vs_models_grid}
\end{figure*}

Pooling across models, quadrants, and stimulus types, the mean threshold was $6.87$ DT units for hue and $10.62$ DT units for chroma, and discs yielded $7.65$ DT units and blobs $9.83$ DT units. The corresponding human means were $2.86$ and $4.81$ DT units for hue and chroma, and $3.66$ and $4.01$ DT units for discs and blobs. Models were therefore roughly 2--3 times less sensitive, i.e. higher thresholds, than humans in absolute terms, but showed the same ordinal pattern across all four conditions. A linear mixed-effects model (LMM) on log-transformed thresholds confirmed both effects (see Appendix \ref{app:lmm} for more information). Hue thresholds were significantly lower than chroma thresholds ($\hat\beta = -0.521$, $p < 0.001$), corresponding to hue thresholds averaging $0.59$ times chroma thresholds. Disc thresholds were significantly lower than blob thresholds ($\hat\beta = -0.296$, $p < 0.001$). The interaction between hue dimension and stimulus type was not significant ($p = 0.37$), i.e. moving from discs to blobs raised hue and chroma thresholds by a similar factor. This last result departs from the human data, in which blobs raise chroma thresholds (by 10--21\% across quadrants) but leave hue thresholds unchanged \citep{hedjar2025importance}. In the models, by contrast, hue thresholds were higher for blobs than for discs in almost all the models. Figure~\ref{fig:human_vs_models_grid} illustrates these effects alongside the human reference for Gemini 3.1 Flash Lite and the largest open-weight model in each family.

\subsubsection*{Quadrant-dependent chroma-to-hue differences}

The human-like structure extended to the quadrant-dependent pattern of the chroma-to-hue asymmetry. In the human data, the asymmetry is largest in the bluish (Q2) and orangish (Q4) quadrants and smallest in the purplish (Q1) and greenish (Q3) quadrants. The same ordering was observed in the VLMs: averaging
with the geometric mean across all models, the chroma-to-hue ratio was $2.28$ in Q2 and $2.44$ in Q4, compared with $1.47$ in Q1 and $1.25$ in Q3. This rank order held separately for blobs and discs, and 18 (discs) and 1 (blobs) models satisfied it individually.
 
\begin{figure*}[htbp]
    \centering
    \includegraphics[width=\textwidth]{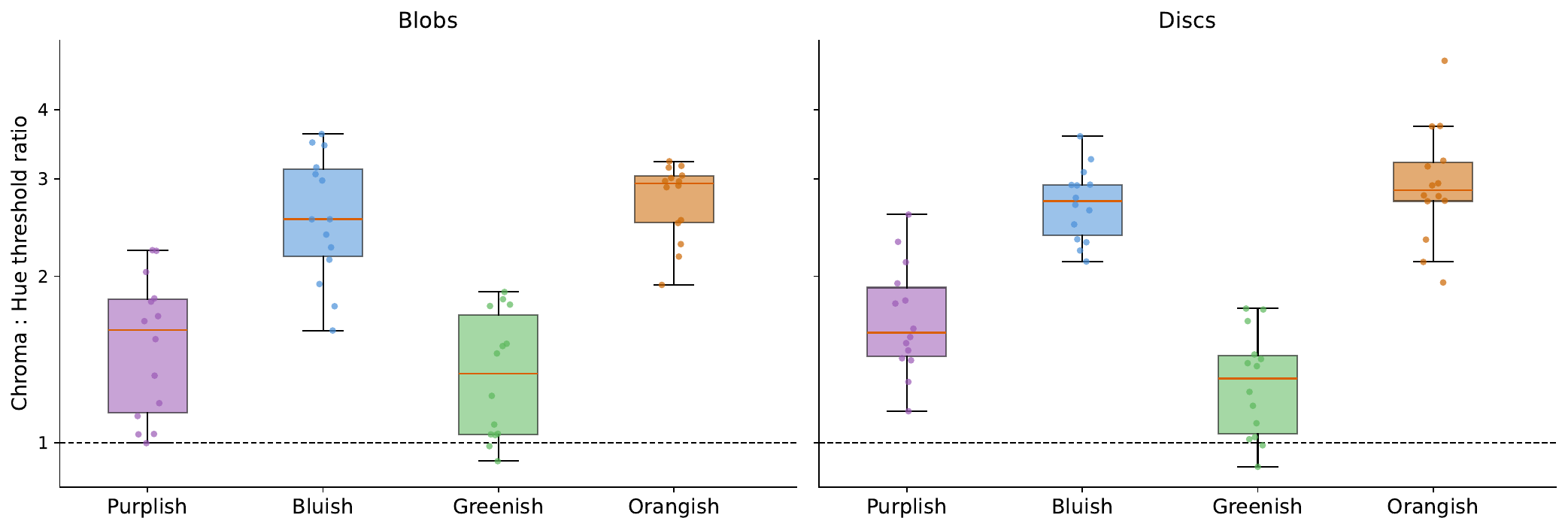}
    \caption{\textbf{Chroma-to-hue threshold ratio across DKL quadrants:} Each point is one model, and box plots summarize the distribution within each quadrant, shown separately for three-dimensional blobs (left) and two-dimensional discs (right). Ratios above 1 indicate higher thresholds for chroma than for hue. The figure includes the 14 models with more than 2B parameters (13 open-weight models and Gemini 3.1 Flash Lite). The asymmetry is largest in the bluish and orangish quadrants and smallest in the purplish and greenish quadrants in both panels, as in the human data of \cite{hedjar2025importance}.}
    \label{fig:ratio_by_quadrant}
\end{figure*}

The LMM revealed a significant quadrant $\times$ color-dimension interaction. The hue--chroma difference was disproportionately large in the bluish and orangish quadrants, and substantially reduced in the greenish ($\hat\beta = 0.604$, $p < 0.001$) and purplish quadrants ($\hat\beta = 0.441$, $p < 0.001$). The models therefore did not simply show a generic hue advantage, they reproduced the more specific, quadrant-dependent non-uniformity found in human observers (see Section~\ref{sec:discussion} for a caveat on its interpretation). 
Figure~\ref{fig:ratio_by_quadrant} shows chroma-to-hue ratio across quadrants for the 14 models above 2B parameters. The five smallest models are excluded because their thresholds lie near the upper end of the stimulus range, which pushes their ratios towards 1 regardless of quadrant, but their thresholds are included in Table \ref{tab:ratio_table} and Figure \ref{fig:ratio_heatmap}.

\subsection{Discrimination thresholds improve with model scale}
\label{sec:scaling}

We next examined whether sensitivity changed systematically with model size. Across the 18 open-weight models, larger models consistently produced lower thresholds. Adding log-transformed total parameter count to the LMM revealed a significant negative relationship with chroma thresholds ($\hat\beta = -0.159$, $p < 0.001$), corresponding to roughly a 10\% reduction per doubling of parameters. The effect was significantly stronger for hue ($\hat\beta = -0.126$ for the interaction, $p < 0.001$), giving a combined hue slope of $-0.285$, or approximately 18\% per doubling. Scaling therefore increased the hue advantage (the chroma-to-hue ratio) rather than improving overall sensitivity by a common factor.

\begin{figure*}[htbp]
    \centering
    \includegraphics[width=\textwidth]{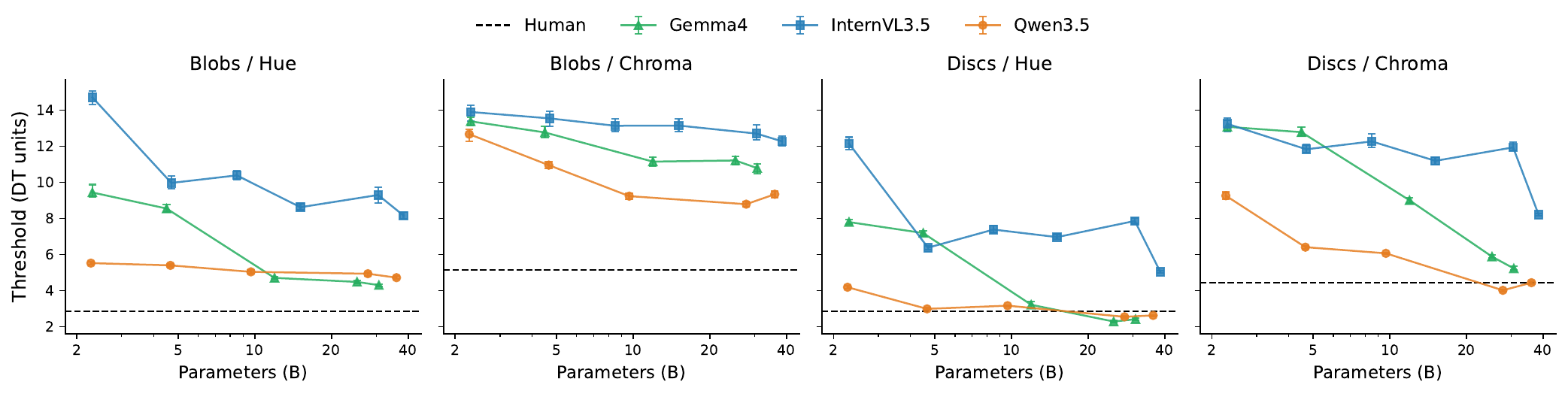}
    \caption{\textbf{Color-discrimination thresholds as a function of model size:} Thresholds (pooled across quadrants) plotted against total parameter count on a logarithmic axis, for blobs (left two panels) and discs (right two panels), each split into hue and chroma. Lines connect models within each open-weight family. The horizontal dashed line marks the corresponding pooled human threshold. Thresholds decrease with parameter count in all three families, more steeply for hue than for chroma. The largest models reach or fall below the human reference only for discs (two rightmost panels), whereas blob thresholds remain well above it.}
    \label{fig:scaling_with_human}
\end{figure*}

Family-level differences persisted after controlling for size. InternVL3.5 showed significantly higher thresholds than Gemma4 at a given parameter count ($\hat\beta = 0.357$, $p < 0.001$), while Qwen3.5 showed significantly lower thresholds ($\hat\beta = -0.176$, $p = 0.034$). Figure~\ref{fig:scaling_with_human} shows the scaling trajectories for all three families and both stimulus types.

\subsection{Convergence toward human sensitivity}
\label{sec:convergence}

To characterize how closely models approached human performance, we divide each model threshold by the human threshold for the same condition, $R = T_{\text{model}}/T_{\text{human}}$. A value of $R = 1$ indicates that the model threshold matches the human one; $R > 1$ indicates that the model needs a larger color difference than humans (lower sensitivity), and $R < 1$ a smaller one (higher sensitivity). Table~\ref{tab:ratio_table} and Figure~\ref{fig:ratio_heatmap} report the geometric mean of $R$ across the four DKL quadrants, by model and condition.

Overall geometric-mean ratios decreased with size within Qwen3.5 ($3.68$ at 0.87B to $1.26$ for the 36B model) and Gemma4 ($2.81$ at 2.3B to $1.33$ at 30.7B). InternVL3.5 showed a weaker and less consistent progression ($3.70$ at 1.1B to $2.10$ at 38.4B) but also showed a decrease. Gemini 3.1 Flash Lite reached an overall ratio of $1.28$, comparable to the largest Qwen3.5 models. The convergence depended strongly on stimulus type. Of the 304 model $\times$ condition estimates, 28 (9.2\%) had ratios below 1; 27 of these were disc conditions, and only 1 was a blob condition (Gemini 3.1 Flash Lite, hue, Q4; ratio $0.98$). For disc/hue, the largest models of Qwen3.5 and Gemma4 were below the human mean: ratios were $0.82$ for Gemma4-26B-A4B-it, $0.86$ for Gemma4-31B-it, $0.88$ for Qwen3.5-27B and $0.91$ for Qwen3.5-35B-A3B. For disc/chroma, Qwen3.5-27B and Qwen3.5-35B-A3B reached ratios of $0.91$ and $0.98$, respectively. In contrast, no model approached the human mean for blobs: the best blob/hue ratio was $1.24$ and the best blob/chroma ratio $1.51$ (both Gemini 3.1 Flash Lite), and among open-weight models $1.48$ (Gemma4-31B-it) and $1.70$ (Qwen3.5-27B). A clear gap remained for shaded three-dimensional objects at every scale tested.

\begin{table*}[h]
\centering
\small
\caption{\textbf{Human-relative discrimination thresholds.} Threshold ratio $R = T_{\text{model}}/T_{\text{human}}$ (geometric mean across quadrants) for each combination of stimulus type and color dimension, and the overall geometric mean across all four conditions. Values above 1 indicate higher thresholds than the human mean; values below 1 (model threshold below the human mean) are shown in \textbf{bold}. Models grouped by family and ordered by parameter count. Rows for InternVL3.5-14B training-stage checkpoints are included at the bottom of the family block for completeness.}
\label{tab:ratio_table}
\begin{tabular}{llr rrrrr}
\toprule
Family & Model & Params (B) & Blobs/Hue & Blobs/Chroma & Discs/Hue &
Discs/Chroma & Overall \\
\midrule
Gemini & Gemini3.1-flash-lite & --- & 1.24 & 1.51 & \textbf{0.99} & 1.42 & 1.28 \\
\midrule
\multirow{5}{*}{Gemma4}
 & Gemma4-E2B-it       & 2.3  & 3.11 & 2.64 & 2.55 & 2.97 & 2.81 \\
 & Gemma4-E4B-it       & 4.5  & 2.73 & 2.50 & 2.40 & 2.90 & 2.62 \\
 & Gemma4-12B-it       & 12.0 & 1.62 & 2.17 & 1.10 & 2.03 & 1.67 \\
 & Gemma4-26B-A4B-it   & 25.2 & 1.55 & 2.16 & \textbf{0.82} & 1.31 & 1.38 \\
 & Gemma4-31B-it       & 30.7 & 1.48 & 2.07 & \textbf{0.86} & 1.17 & 1.33 \\
\midrule
\multirow{10}{*}{InternVL3.5}
 & InternVL3.5-1B      & 1.1  & 5.14 & 2.69 & 4.39 & 3.08 & 3.70 \\
 & InternVL3.5-2B      & 2.3  & 5.32 & 2.74 & 4.37 & 3.00 & 3.72 \\
 & InternVL3.5-4B      & 4.7  & 3.25 & 2.66 & 2.04 & 2.67 & 2.62 \\
 & InternVL3.5-8B      & 8.5  & 3.55 & 2.58 & 2.34 & 2.75 & 2.77 \\
 & InternVL3.5-14B     & 15.1 & 2.74 & 2.58 & 2.20 & 2.51 & 2.50 \\
 & InternVL3.5-30B-A3B & 30.5 & 2.93 & 2.49 & 2.42 & 2.70 & 2.63 \\
 & InternVL3.5-38B     & 38.4 & 2.64 & 2.40 & 1.67 & 1.84 & 2.10 \\
 \cmidrule{2-8}
 & ~~~14B-Pretrained   & 15.1 & 3.14 & 2.65 & 2.16 & 2.75 & 2.65 \\
 & ~~~14B-Instruct     & 15.1 & 3.01 & 2.58 & 2.41 & 2.60 & 2.64 \\
 & ~~~14B-MPO          & 15.1 & 2.88 & 2.59 & 2.26 & 2.51 & 2.55 \\
\midrule
\multirow{6}{*}{Qwen3.5}
 & Qwen3.5-0.8B        & 0.9  & 4.45 & 2.84 & 4.67 & 3.12 & 3.68 \\
 & Qwen3.5-2B          & 2.3  & 1.83 & 2.44 & 1.51 & 2.03 & 1.92 \\
 & Qwen3.5-4B          & 4.7  & 1.77 & 2.11 & 1.07 & 1.45 & 1.55 \\
 & Qwen3.5-9B          & 9.7  & 1.70 & 1.76 & 1.12 & 1.37 & 1.46 \\
 & Qwen3.5-27B         & 27.8 & 1.65 & 1.70 & \textbf{0.88} & \textbf{0.91} & 1.22 \\
 & Qwen3.5-35B-A3B     & 36.0 & 1.58 & 1.79 & \textbf{0.91} & \textbf{0.98} & 1.26 \\
\bottomrule
\end{tabular}
\end{table*}

\subsubsection*{Structural and absolute alignment}

We also quantified alignment separately from overall sensitivity level. Structural alignment, measured as the Pearson correlation between model and human chroma-to-hue ratios across the eight quadrant $\times$ stimulus-type conditions, was highest for Gemini 3.1 Flash Lite ($r = 0.82$) and Qwen3.5 (mean $r = 0.76$), followed by Gemma4 (mean $r = 0.67$). InternVL3.5 was markedly weaker (mean $r = 0.35$), with negative correlations at the two smallest sizes. Within Qwen3.5, structural alignment increased from $r = 0.37$ at 0.87B to $r = 0.79$--$0.84$ from 2.3B on, reaching $r = 0.91$ at 36B. Absolute alignment, measured as RMSE across the individual conditions, followed the same family ordering: 2.01 for Gemini, 2.27--2.44 for the two largest Qwen3.5 models, 3.10--3.35 for the two largest Gemma4 models, and 5.24--9.82 across InternVL3.5 (Table~\ref{tab:alignment}). The families that converged most closely in magnitude also reproduced the relative human pattern most faithfully.

\begin{table*}[h]
\centering
\small
\caption{\textbf{Alignment between VLM and human color discrimination:} \textit{Structural alignment:} Pearson $r$ between model and human chroma-to-hue ratios across the eight quadrant $\times$ stimulus-type conditions ($n = 8$ pairs per model). \textit{Absolute alignment:} RMSE between model and human thresholds (DT units) across the 16 individual conditions. Higher $r$ and lower RMSE indicate closer correspondence to the human pattern. Models grouped by family and ordered by parameter count.}
\label{tab:alignment}
\begin{tabular}{llr rr r}
\toprule
Family & Model & Params (B) & Pearson $r$ & $p$ & RMSE \\
\midrule
Gemini & Gemini3.1-flash-lite & --- & 0.82 & .013 & 2.01 \\
\midrule
\multirow{5}{*}{Gemma4}
 & Gemma4-E2B-it       & 2.3  & 0.58 & .133 & 7.58 \\
 & Gemma4-E4B-it       & 4.5  & 0.68 & .066 & 7.00 \\
 & Gemma4-12B-it       & 12.0 & 0.49 & .217 & 3.96 \\
 & Gemma4-26B-A4B-it   & 25.2 & 0.80 & .017 & 3.35 \\
 & Gemma4-31B-it       & 30.7 & 0.82 & .014 & 3.10 \\
\midrule
\multirow{7}{*}{InternVL3.5}
 & InternVL3.5-1B      & 1.1  & $-$0.07 & .873 & 9.66 \\
 & InternVL3.5-2B      & 2.3  & $-$0.01 & .984 & 9.82 \\
 & InternVL3.5-4B      & 4.7  & 0.45 & .264 & 7.19 \\
 & InternVL3.5-8B      & 8.5  & 0.43 & .283 & 7.42 \\
 & InternVL3.5-14B     & 15.1 & 0.68 & .064 & 6.77 \\
 & InternVL3.5-30B-A3B & 30.5 & 0.53 & .172 & 7.17 \\
 & InternVL3.5-38B     & 38.4 & 0.47 & .239 & 5.24 \\
\midrule
\multirow{6}{*}{Qwen3.5}
 & Qwen3.5-0.8B        & 0.9  & 0.37 & .365 & 9.77 \\
 & Qwen3.5-2B          & 2.3  & 0.84 & .009 & 4.97 \\
 & Qwen3.5-4B          & 4.7  & 0.79 & .021 & 3.54 \\
 & Qwen3.5-9B          & 9.7  & 0.82 & .014 & 2.65 \\
 & Qwen3.5-27B         & 27.8 & 0.84 & .010 & 2.27 \\
 & Qwen3.5-35B-A3B     & 36.0 & 0.91 & .002 & 2.44 \\
\bottomrule
\end{tabular}
\end{table*}

\subsection{Scaling persists with a fixed vision encoder and across post-training stages}
\label{sec:confounds}

\subsubsection*{Vision-encoder size}
\label{sec:encoder}

\begin{figure*}[htbp]
    \centering
    \includegraphics[width=\textwidth]{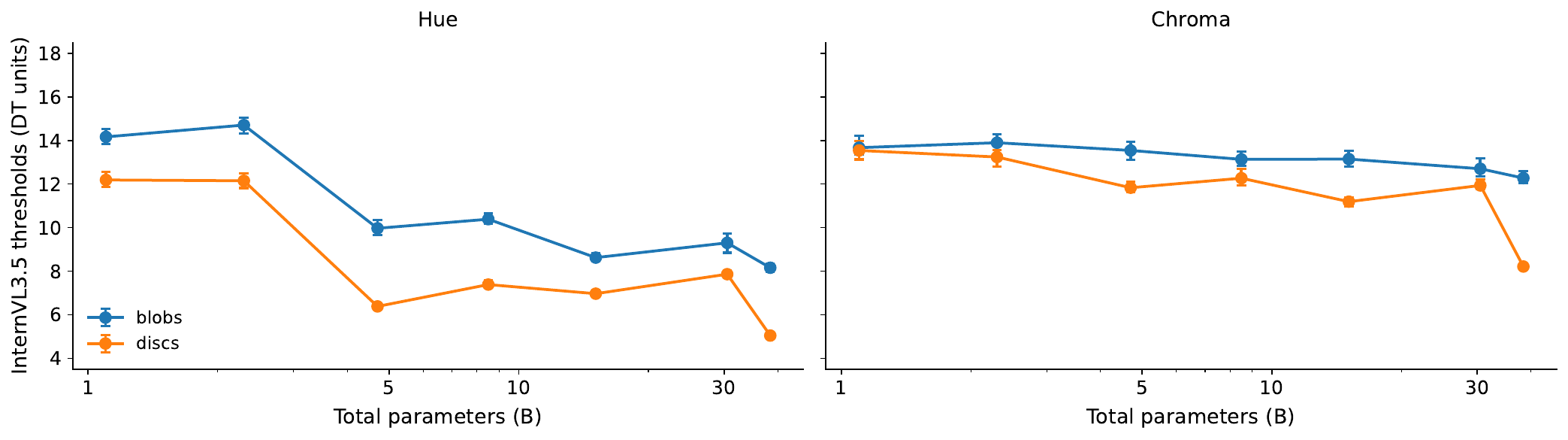}
    \caption{\textbf{Scaling within InternVL3.5 with fixed vision encoder:} Pooled thresholds for InternVL3.5 models plotted against total parameter count (log scale). Six of the seven models share an approximately 0.30B encoder, and only the 38.4B model uses a larger encoder (5.5B). Threshold declines with total model size across the encoder-constant range, particularly for hue.}
    \label{fig:encoder_confound}
\end{figure*}

A potential confound is that larger models are usually paired with larger vision encoders. InternVL3.5 provides a direct test: its vision encoder is fixed at 0.30B parameters across six of the seven sampled sizes (1.1B to 30.5B), changing only for the 38.4B model (5.5B encoder). Hue thresholds still declined with total model size within this encoder-constant subset ($\hat\beta \approx -0.213$), indicating that the language-model component contributed to the scaling effect independently of the encoder. This agrees with \cite{hyeonwoo2025eye}, who found that VLMs sharing the same vision encoder became more sensitive to shape differences as the language model grew. When total and encoder parameter counts were entered as competing predictors across the 17 models with documented encoder sizes, total parameter count remained significant ($\hat\beta = -0.187$, $p < 0.001$) while encoder size did not ($\hat\beta = -0.081$, $p = 0.125$), despite the two being substantially correlated ($r = 0.63$). Figure~\ref{fig:encoder_confound} illustrates the encoder-constant scaling within InternVL3.5.

\subsubsection*{Post-training stage}
\label{sec:checkpoints}

\begin{figure*}[htbp]
    \centering
    \includegraphics[width=\textwidth]{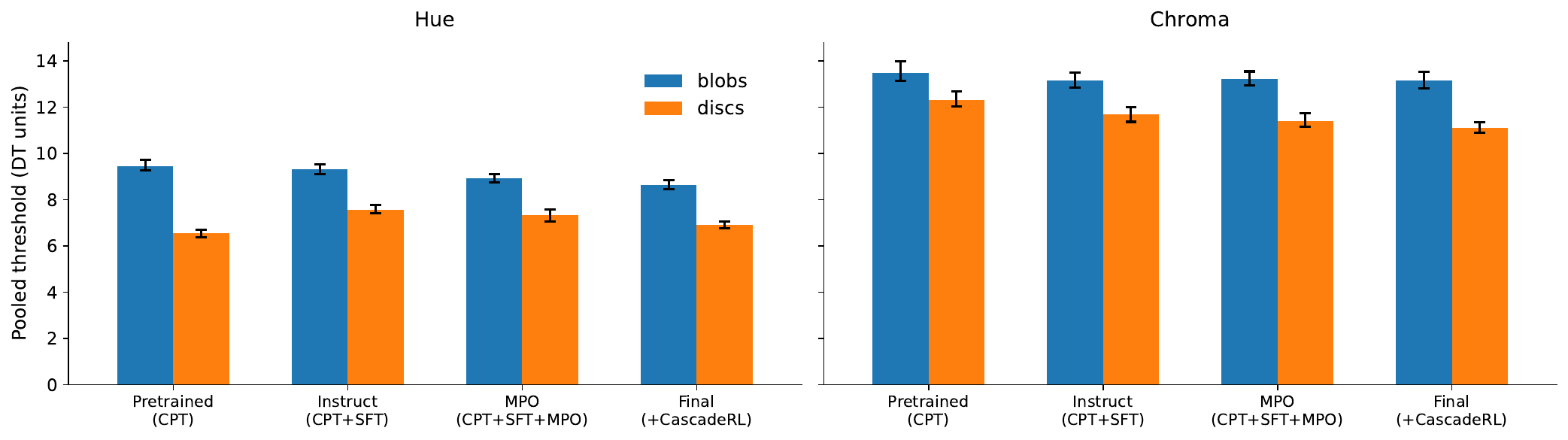}
    \caption{\textbf{Color-discrimination thresholds across InternVL3.5-14B training stages.} Thresholds for the four publicly available checkpoints (Pretrained, Instruct, MPO and Final release), all at an identical 15.1B parameters. Total parameter count is fixed, so differences across the panel reflect training stage. The observed differences are small relative to the scaling effects in Figure~\ref{fig:scaling_with_human}.}
    \label{fig:checkpoint_comparison}
\end{figure*}

We also compared four InternVL3.5-14B checkpoints spanning successive stages of the public training pipeline: Pretrained, Instruct, MPO, and the standard final release. Chroma thresholds were largely stable across stages ($13.1$--$13.5$ DT units for blobs, $11.2$--$12.2$ for discs). Hue thresholds for blobs declined modestly across the pipeline ($9.45$ $\to$ $8.62$ DT units), while disc/hue thresholds were non-monotonic ($6.6$--$7.8$ DT units). Overall, changes across training stages were smaller than the multi-fold differences across the parameter-count range, and the human-relative ratios for all four checkpoints clustered tightly between $2.50$ and $2.65$ (Table~\ref{tab:ratio_table}). Within this comparison, the training stage explains only a small fraction of the variation that model scale explains. Figure~\ref{fig:checkpoint_comparison} shows the thresholds across the four checkpoints.

\section{Discussion and Conclusion}
\label{sec:discussion}

The central finding is that VLMs evaluated as black-box behavioral observers reproduce the principal qualitative signatures of human chromatic discrimination: hue thresholds were below chroma thresholds, disc thresholds were below blob thresholds, and the chroma-to-hue asymmetry was largest for bluish and orangish colors, as in human observers. In absolute terms, however, the models remained roughly 2--3 times less sensitive than humans on average, so the agreement is one of pattern rather than of magnitude.

The quadrant result needs careful interpretation, and the argument differs for humans and models. For human observers, the stimuli were defined in equal steps of DT units, a space normalized to human detection thresholds, so the stimuli themselves do not produce the quadrant pattern. It has instead been linked to the chromatic statistics of the environment \citep{olkkonen2008color, hansen2008chromatic, giesel2009discrimination}: orange hues dominate the chromatic samples of fifteen image and reflectance databases, while purple hues are rare \citep{hedjar2026environmental}. The models, however, did not receive DKL coordinates but RGB pixel values, and in RGB a fixed DT step produces a relatively larger hue difference in the bluish and orangish quadrants than in the purplish and greenish ones (Appendix~\ref{app:colorspace}). A model equally sensitive to all RGB differences would therefore already show the human rank order across quadrants, but only weakly: its chroma-to-hue ratios range from 0.89 to 1.11, a factor of 1.25 between the highest and lowest quadrant. It would show no overall hue advantage, since the geometric mean of its four ratios is 1.00.

The models' quadrant modulation is much stronger, a factor of 2.0 for the VLM average against 1.8 for humans, so most of it must come from the models themselves. A plausible source is, as in humans, the statistics of natural images on which VLMs are trained. In convolutional networks, training on natural images reproduces the human hue-superiority asymmetry. In contrast, training on hue-inverted images, which are also RGB images, reverses it \citep{hedjar2026environmental}, so training statistics can override the geometry of the input encoding. Distances in CIELAB \citep{cie2004colorimetry} and CIEDE2000 \citep{luo2001ciede2000, sharma2005ciede2000} reproduce the rank order more strongly (a factor of about 2.7), but both spaces were derived from human color-discrimination data, so this shows consistency with human color-difference metrics rather than a cause. The overall hue advantage, in contrast, is fully produced by none of these stimulus-based measures: the geometric mean of the four ratios is 1.01 for CIELAB and only 1.47 for CIEDE2000, against 1.60 for humans and 1.83 for the VLMs. This is consistent with \cite{park2026inherit}, who found that VLM color discrimination follows the perceptual CIEDE2000 metric more closely than the geometry of the sRGB input. It therefore remains the most distinctive signature shared by humans and models. Our design, however, cannot establish a causal link with training statistics. The causal evidence comes from convolutional networks whose training statistics were manipulated, whereas we evaluated pretrained VLMs whose training data are not under our control and, in several cases, not fully documented. So, the appropriate framing is behavioral rather than mechanistic equivalence: the same output pattern could arise from very different internal computations, and distinguishing them would require access to internal representations or control over training data.

An informative finding is one of partial failure. Even the largest models showed a much larger deficit for shaded 3D blobs than for 2D discs, and this gap grew with model size. For Qwen3.5, the blob-to-disc threshold ratio increased from approximately $1.0$ at 0.87B to $1.99$ at 36B, against a human ratio of $1.00$ to $1.16$, and a similar widening is visible in the other two families (Table~\ref{tab:ratio_table}). Blob thresholds did improve with scale, but far less than disc thresholds did, so larger models gained mostly on flat stimuli. The pattern also departs from the human data in a second way. In humans, shading raises chroma thresholds by a factor of approximately 1.16 while leaving hue thresholds unchanged \citep{hedjar2025importance}, consistent with discrimination being tuned to the chromatic variation of natural objects \citep{hansen2008chromatic}. In the models, the blob penalty affected hue as well as chroma: hue thresholds were higher for blobs than for discs in 18 of the 19 models, by a similar factor to chroma. The largest Qwen3.5 and Gemma4 models exceeded the human mean for disc hue, yet stayed well below it for blob hue (Table~\ref{tab:ratio_table}). Thus, the models show the direction of the human blob effect, but not its selectivity for chroma. Several explanations are possible: models may not discount within-object shading variation as task-irrelevant, or they may lack any analogue of the observer's adaptation to the illuminant. They may also be limited by patch-level image encoding or by little training experience with controlled, isoluminant-like chromatic differences on shaded objects.

Scaling improved sensitivity across all three open-weight families, but selectively: hue thresholds fell approximately 18\% per doubling of parameters versus 10\% for chroma, so the hue advantage grew with scale. The trend was clear in Qwen3.5 and Gemma4 and weaker in InternVL3.5, so we describe it as a systematic improvement and not a strictly monotonic one. Total parameter count is also confounded with architecture or training data, so we do not interpret the slope as an effect of capacity alone. Some evidence suggests that the gain originates at least partly in the language-model component. Within InternVL3.5, hue thresholds declined across a roughly 30-fold range of total parameters while the vision encoder was held fixed, and encoder size did not predict thresholds when entered alongside total size. It is also compatible with the finding that, in convolutional networks, alignment with human chromatic sensitivity can already be present in early layers \citep{hedjar2026environmental}: our result concerns how behavior changes with scale, not where in the network the chromatic information is represented. Also, we found that post-training contributed little. The four InternVL3.5-14B checkpoints spanning the public training pipeline differed by at most about 17\% in threshold, which suggests that the chromatic discrimination structure is established mainly during pretraining and is largely unaffected by instruction tuning or preference optimization. In fact, InternVL3.5 was a consistent outlier, showing lower sensitivity and weaker structural alignment with the human quadrant pattern than Qwen3.5 or Gemma4 at comparable parameter counts (mean Pearson $r = 0.35$ vs.\ $0.76$ and $0.67$). This difference persisted across scales and was not explained by encoder size, which points to architectural or training-data factors that behavioral data alone cannot resolve. It also illustrates that matching human chromatic structure is not an automatic consequence of training on natural images.

\subsection*{Limitations}

Some limitations should be kept in mind. First, the human reference comes from a single study with 12 observers, collected under viewing conditions that have no direct equivalent for models. In particular, although the RGB values were the same, models received them as raw 8-bit values, whereas humans saw them as calibrated light. Second, all models were queried with a single task prompt and generation settings, although a control with Qwen3.5-9B showed that the thresholds and their structure are robust to the prompt wording (Appendix~\ref{app:prompt_sensitivity}) and we used the recommended sampling settings so that the models follow their standard generation pipeline. Third, the closed model has no disclosed size, so it could not enter the scaling analyses. Finally, our design evaluates pretrained models behaviorally, so it cannot isolate how much of each effect stems from the training data itself.

\subsection*{Conclusion}

A psychophysical protocol developed for human vision, applied with the original stimuli, task and threshold criterion, yields structured and quantitatively interpretable chromatic discrimination behavior in VLMs. The models reproduce the human hue advantage, the quadrant ordering of the chroma-to-hue asymmetry and the disc advantage over shaded objects, and their sensitivity improves systematically with scale, bringing the largest models to or beyond the human mean for several disc conditions. These signatures plausibly reflect exposure to natural chromatic statistics, as suggested for humans and convolutional networks \citep{hedjar2026environmental}, and to human-generated image data \citep{park2026inherit}. The persistent deficit for shaded three-dimensional objects, including a loss of hue sensitivity that humans do not show, marks a clear boundary of the alignment: current VLMs do not handle the chromatic and photometric complexity of shaded objects as human observers do, and closing that gap may require more than larger models.

\section*{Data and code availability}

The stimulus image dataset and human reference psychophysical thresholds were originally obtained from \cite{hedjar2025importance}, publicly available on Zenodo \cite{hedjar2025dataset}. The evaluated model response logs, fitted psychometric function parameters, bootstrap threshold distributions, and the complete Python analysis scripts to reproduce all figures and statistical analyses will be publicly available on GitHub.

\section*{Acknowledgements}
The work was partially funded by the Spanish Government and the EU under the MCIN/AEI/FEDER/UE Grant PID2023-152133NB-I00 and by the BBVA Foundations of Science program in Maths, Stats, Comp. Sci. and AI, grant VIS4NN: \emph{Vision Science for Artificial Neural Networks}. 

\section*{CRediT authorship contribution statement}
\begin{sloppypar}
\noindent\textbf{Pablo Hernández-Cámara:} Conceptualization, Methodology, Software, Investigation, Writing - Original draft preparation.
\textbf{Emma Amorós-Belda:} Data curation, Software, Results analysis, Writing-editing.
\textbf{Raúl Santos-Rodriguez:} Methodology, Validation, Writing-editing.
\textbf{Alexandra Gomez-Villa:} Methodology, Validation, Writing-editing.
\textbf{Jesus Malo:} Methodology, Validation, Writing-editing, Funding.
\textbf{Valero Laparra:} Methodology, Validation, Writing-editing, Funding.
\end{sloppypar}

\bibliographystyle{plainnat}
\bibliography{cas-refs}

\appendix

\section{Task Prompt Specification}
\label{app:prompt}

Each model was queried zero-shot, with no system prompt added beyond the task instructions. The input consisted of the 4AFC odd-one-out stimulus image, containing four items in a $2 \times 2$ grid, together with a text prompt requesting a JSON answer. The two stimulus types used slightly different prompts.

\noindent Blobs:
\begin{quote}
\small
\texttt{Identify the blob that is the odd-one-out based strictly on color. Ignore any variations in shape, size, or position.\\
For 'choice' select the correct one between: top-left, top-right, bottom-left, bottom-right.\\
Respond ONLY with the selected position and the reason, and always following this structure: \{"choice":"selected\_choice", "reason":"choice\_reason"\}}
\end{quote}

\noindent Discs:
\begin{quote}
\small
\texttt{Identify the disc that is the odd-one-out based strictly on color. Ignore any variations in size or position.\\
For 'choice' select the correct one between: top-left, top-right, bottom-left, bottom-right.\\
Respond ONLY with the selected position and the reason, and always following this structure: \{"choice":"selected\_choice", "reason":"choice\_reason"\}}
\end{quote}

\section{Inference and Decoding Settings}
\label{app:decoding}

Table~\ref{tab:decoding} lists the inference settings used for each model family. Within a family, all sizes and checkpoints used the same settings. Sampling parameters follow the values recommended by each model's developers, with the rationale given in Section~\ref{sec:models}. Open-weight models were run with Hugging Face \texttt{transformers}.

\begin{table}[h]
\centering
\footnotesize
\setlength{\tabcolsep}{3pt}
\caption{\textbf{Decoding settings per model family.} Temp.: sampling temperature. Top-$p$: nucleus-sampling threshold. Top-$k$: number of highest-probability tokens retained. Thinking: optional reasoning mode.}
\label{tab:decoding}
\begin{tabular}{lcccc}
\toprule
Family & Temp. & Top-$p$ & Top-$k$ &  Thinking \\
\midrule
Qwen3.5 & 0.7 & 0.8 & 20 & off \\
Gemma 4 & 1.0 & 0.95 & 64 & off \\
InternVL3.5 & 1.0 & 1.0 & 50 & off \\
Gemini 3.1 Flash Lite$^{a}$ & default & default & default & default \\
\bottomrule
\end{tabular}

\vspace{2pt}
\begin{minipage}{\linewidth}
\scriptsize
$^{a}$Queried through the Google AI API (model \texttt{gemini-3.1-flash-lite}) with the API's default sampling.
\end{minipage}
\end{table}

\section{Linear Mixed-Effects Model Specification}
\label{app:lmm}

To assess how chromatic discrimination thresholds vary systematically across color dimensions, stimulus geometries, DKL color quadrants, model families, and parameter capacity, we fitted a linear mixed-effects model (LMM) with maximum likelihood estimation using the \texttt{statsmodels} library \citep{seabold2010statsmodels} in Python.

\subsection{Model Formulation}

Threshold measurements are strictly positive and exhibit multiplicative variations, and consequently, the dependent variable was log-transformed as $y = \log(\text{threshold})$. To account for the hierarchical structure and non-independence arising from repeated measures (each model configuration contributes 16 distinct threshold measurements across the condition combinations), model identity was specified as a random intercept:
\begin{align}
\log(\text{threshold}_{ij}) &= \mathbf{x}_{ij}^\top \boldsymbol{\beta} + u_i + \varepsilon_{ij}, \\
u_i &\sim \mathcal{N}(0, \sigma_u^2), \quad \varepsilon_{ij} \sim \mathcal{N}(0, \sigma_\varepsilon^2),
\end{align}
where $\log(\text{threshold}_{ij})$ is the $j$-th condition threshold for model $i$, $\mathbf{x}_{ij}$ is the design vector of fixed predictors, $\boldsymbol{\beta}$ is the vector of fixed-effect regression coefficients, $u_i$ is the random intercept for model $i$, and $\varepsilon_{ij}$ is the residual error term.

\subsection{Coefficient Interpretation}

Because the outcome variable is log-transformed, a fixed-effect coefficient $\hat{\beta}$ corresponds to a multiplicative change by a factor of $e^{\hat{\beta}}$ on the raw detection-threshold (DT) unit scale. For the log-transformed parameter count, a parameter doubling ($2\times$) scales thresholds by $2^{\hat{\beta}} = e^{\hat{\beta} \ln 2}$. The complete fixed-effects parameter estimates, standard errors, Wald $z$-statistics, and two-sided $p$-values are reported in Table~\ref{tab:lmm}.

\begin{table}[h]
\centering
\footnotesize
\caption{\textbf{Linear mixed-effects model of VLM color-discrimination thresholds.} Dependent variable: $\log(\text{threshold})$. Fixed effects: color dimension, stimulus type, quadrant, family, and $\log(\text{total parameters})$ with interactions as shown. Model identity as a random intercept, accounting for the fact that each model contributes 16 non-independent threshold estimates. Reference levels: Chroma, Blobs, Bluish quadrant, Gemma4 family. All coefficients are therefore interpreted relative to a Gemma4 model evaluated on blob stimuli in the bluish quadrant on a chroma judgment. $\hat\beta$: estimated coefficient on the log-threshold scale, a coefficient of $\hat\beta$ corresponds to a multiplicative effect of $e^{\hat\beta}$ on the original DT-unit scale. SE: standard error of $\hat\beta$. $z = \hat\beta / \text{SE}$: test statistic. $p$: two-sided $p$-value for the null hypothesis $\hat\beta = 0$. $N = 288$ observations, 18 open-weight models (Gemini excluded, parameter count undisclosed. Only each model's standard ``final'' release checkpoint included).}
\label{tab:lmm}
\begin{tabular}{lrrrr}
\toprule
Term & $\hat\beta$ & SE & $z$ & $p$ \\
\midrule
Intercept & 2.840 & 0.099 & 28.62 & $<.001$ \\
Hue & $-$0.521 & 0.079 & $-$6.56 & $<.001$ \\
Discs & $-$0.296 & 0.040 & $-$7.43 & $<.001$ \\
Greenish quadrant & $-$0.157 & 0.056 & $-$2.78 & .005 \\
Orangish quadrant & $-$0.286 & 0.056 & $-$5.08 & $<.001$ \\
Purplish quadrant & $-$0.049 & 0.056 & $-$0.86 & .389 \\
Family: InternVL3.5 & 0.357 & 0.080 & 4.46 & $<.001$ \\
Family: Qwen3.5 & $-$0.176 & 0.083 & $-$2.13 & .034 \\
Hue $\times$ Discs & $-$0.051 & 0.056 & $-$0.90 & .370 \\
Greenish $\times$ Hue & 0.604 & 0.080 & 7.58 & $<.001$ \\
Orangish $\times$ Hue & $-$0.086 & 0.080 & $-$1.07 & .283 \\
Purplish $\times$ Hue & 0.441 & 0.080 & 5.53 & $<.001$ \\
$\log(\text{Total params.})$ & $-$0.159 & 0.029 & $-$5.45 & $<.001$ \\
$\log(\text{Total params.}) \times$ Hue & $-$0.126 & 0.023 & $-$5.40 & $<.001$ \\
\bottomrule
\end{tabular}
\end{table}

\section{Supplementary Threshold-Ratio Heatmap}
\label{app:heatmap}

\begin{figure*}[htbp]
    \centering
    \includegraphics[width=0.85\textwidth]{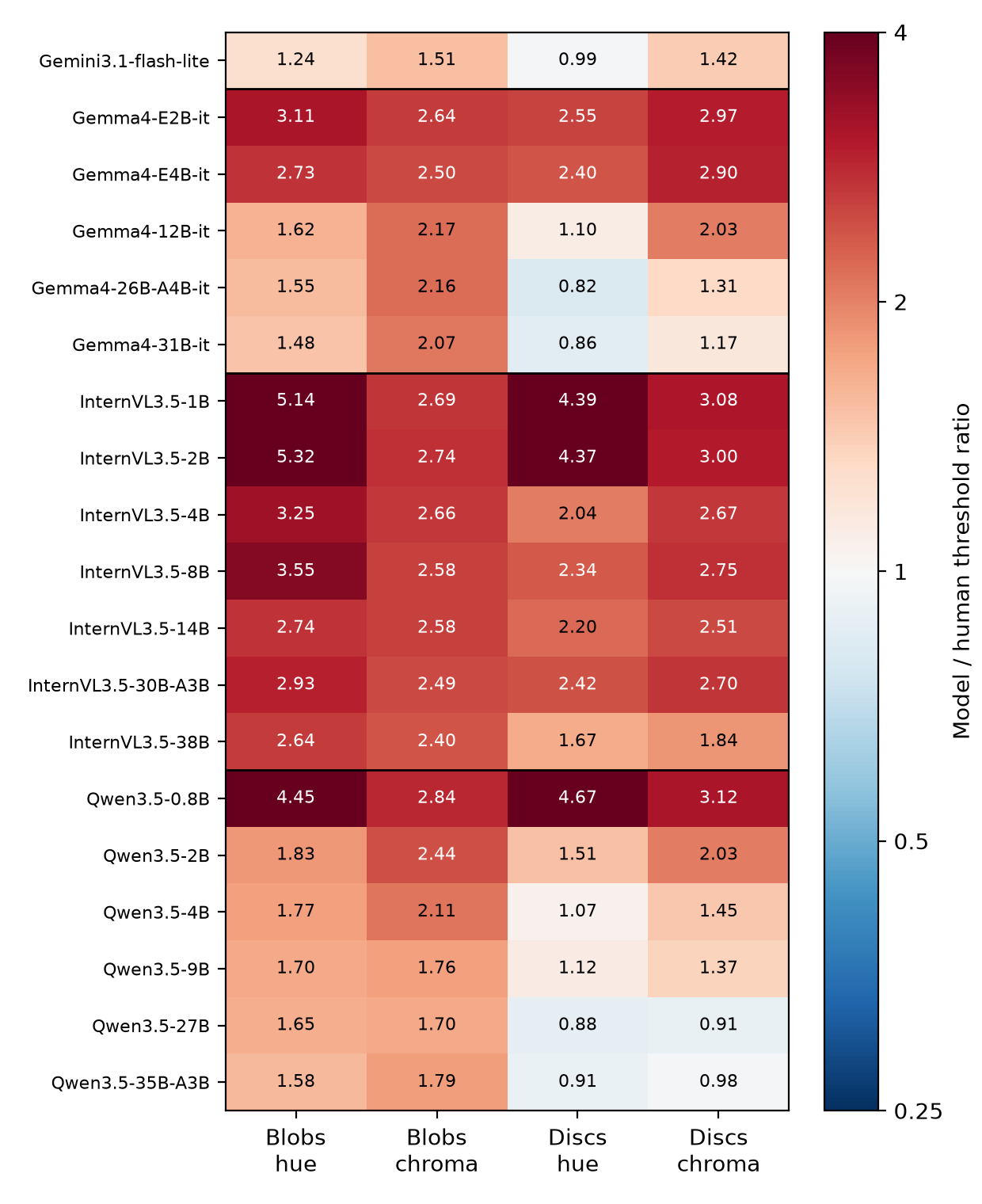}
    \caption{\textbf{Model thresholds relative to human thresholds:} Heatmap of the ratio between each model's threshold and the human mean threshold (geometric mean across quadrants) for the four combinations of stimulus type and color dimension. Models (rows) are grouped by family and ordered by parameter count. Values of 1 (white) indicate equality with the human mean; values above 1 (red) indicate higher thresholds than humans; values below 1 (blue) indicate lower thresholds. The systematic improvement with model size and the markedly stronger convergence for disc than blob conditions are both visible.}
    \label{fig:ratio_heatmap}
\end{figure*}

To complement the tabular report in Table~\ref{tab:ratio_table}, Figure~\ref{fig:ratio_heatmap} illustrates the complete threshold-ratio profile of all evaluated vision-language models relative to the human baseline across the four combinations of stimulus type (2D discs vs.\ 3D blobs) and color dimension (hue vs.\ chroma). 

The threshold ratio (Section~\ref{sec:convergence}) is
\begin{equation}
R = \frac{\bar{T}{\text{model}}}{\bar{T}{\text{human}}},
\end{equation}
where $\bar{T}$ denotes the geometric mean threshold across the four DKL color quadrants for a given condition. Under this parameterization:
\begin{itemize}
\item A value of $1.0$ (white) denotes parity with the mean human threshold.
\item Values above $1.0$ (red palette) denote higher discrimination thresholds in the model than in humans (i.e., lower sensitivity).
\item Values below $1.0$ (blue palette) indicate that the model's discrimination threshold is lower than the human mean (i.e., higher-than-human sensitivity).
\end{itemize}

As visualized across all model families, the convergence toward human precision is strongly asymmetric: while scaling systematically drives disc discrimination into and beyond the human range (blue hues on the right columns), performance on shaded three-dimensional objects remains depressed across all model sizes (persistent red hues on the left columns).

\section{Color-Space Dependence of the Quadrant Pattern}
\label{app:colorspace}

To test how much of the threshold pattern follows from the stimuli themselves, we measured how large a color difference each stimulus step produces in different color spaces, without any model or observer. For each quadrant, we computed the Euclidean distance between the reference disc color and the color of each hue- and chroma-shifted disc in four spaces: (i) the raw RGB pixel values received by the models (root-mean-square error over the three 8-bit channels); (ii) CIELAB \citep{cie2004colorimetry}, reading the pixel values as sRGB, with $\Delta E_{76}$; (iii) CIEDE2000 \citep{luo2001ciede2000, sharma2005ciede2000} on the same CIELAB values; and (iv) DKL coordinates in DT units, the space in which the stimuli were defined.

If a difference is noticed once its distance in a given space reaches a fixed criterion, the threshold for each condition is inversely proportional to the distance produced per DT step, and the predicted chroma-to-hue threshold ratio is the ratio of the distances produced by equal hue and chroma steps, $d_{\text{hue}}/d_{\text{chroma}}$. Table~\ref{tab:colorspace} reports this ratio at the largest step (12.4 DT units, mean of the two directions); the values are nearly the same for smaller steps (for example, geometric means of 1.02, 1.03 and 1.53 for RGB, CIELAB and CIEDE2000 at 4.1 DT units). Blobs were rendered with the same diffuse colors as the discs, so the prediction is the same for both stimulus types.

\begin{sloppypar}
DKL gives a ratio of 1 in every quadrant, as expected from the equal-step design. In RGB, CIELAB and CIEDE2000, a hue step produces a relatively larger color difference in the bluish and orangish quadrants than in the purplish and greenish ones, so all three reproduce the human rank order of chroma-to-hue ratios across quadrants. The size of this modulation differs strongly between spaces: the highest ratio is 1.25 times the lowest in RGB, but about 2.7 times in CIELAB and CIEDE2000, compared with 1.8 for humans and 2.0 for the VLMs. In contrast, the overall hue advantage is absent in RGB and CIELAB, whose ratios have a geometric mean of 1.0, and only partly present in CIEDE2000 (1.47), whose color-difference formula was fitted to human judgments and compresses chroma differences relative to hue differences. Humans and VLMs show a larger hue advantage (1.60 and 1.83 for discs). Simulating a noisy observer that chooses the odd stimulus from these distances, fitted with \textit{psignifit} as for the models, gives the same conclusions.
\end{sloppypar}

\begin{table}[h]
\centering
\footnotesize
\caption{\textbf{Chroma-to-hue ratios predicted by color distances.} Ratio of the color distances produced by equal hue
and chroma steps of 12.4 DT units ($d_{\text{hue}}/d_{\text{chroma}}$, mean of both directions) in raw RGB (RMSE),
CIELAB ($\Delta E_{76}$), CIEDE2000 ($\Delta E_{00}$) and DKL (DT units), compared with the chroma-to-hue threshold
ratios of human observers \citep{hedjar2025importance} and the geometric mean of the 19 VLMs for discs. GM: geometric
mean over quadrants. Q1 purplish, Q2 bluish, Q3 greenish, Q4 orangish.}
\label{tab:colorspace}
\begin{tabular}{l rrrrr}
\toprule
 & Q1 & Q2 & Q3 & Q4 & GM \\
\midrule
Humans (discs)       & 1.19 & 2.17 & 1.40 & 1.79 & 1.60 \\
VLMs (discs)         & 1.55 & 2.35 & 1.24 & 2.51 & 1.83 \\
\midrule
RGB (RMSE)           & 0.89 & 1.11 & 0.89 & 1.11 & 1.00 \\
CIELAB ($\Delta E_{76}$)    & 0.72 & 1.73 & 0.64 & 1.29 & 1.01 \\
CIEDE2000 ($\Delta E_{00}$) & 1.06 & 2.33 & 0.88 & 2.18 & 1.47 \\
DKL (DT units)       & 1.00 & 1.00 & 1.00 & 1.00 & 1.00 \\
\bottomrule
\end{tabular}
\end{table}

\section{Sensitivity to the Task Prompt}
\label{app:prompt_sensitivity}

To assess how much the thresholds depend on the wording of the task prompt, we repeated the disc experiment with Qwen3.5-9B, the intermediate model of its family, using exactly the same stimuli, sampling settings and fitting procedure as in the main analysis. We first re-ran the original prompt (Appendix~\ref{app:prompt}) to estimate the repetition error, and then used two prompts that directed the model to a single color dimension: ``Identify the odd-one-out based on differences in hue. Ignore saturation, brightness, shape and position.'' and ``Identify the odd-one-out based on differences in color saturation. Ignore the hue, shape and position.'', each followed by the same answer-format instructions. 

Re-running the original prompt changed the thresholds by at most 5.2\% (mean absolute difference 1.7\%), in line with the bootstrap confidence intervals. The two directed prompts did not substantially change the thresholds either: averaged over quadrants (geometric mean), hue and chroma thresholds changed by $-4.9\%$ and $-1.9\%$ with the hue prompt, and by $-0.8\%$ and $-2.7\%$ with the saturation prompt. The structure of the results held for every prompt: hue thresholds stayed below chroma thresholds in all quadrants, the chroma-to-hue ratio remained largest in the bluish and orangish quadrants, and its geometric mean over quadrants stayed between 1.89 and 1.98, against 1.95 in the main analysis. Therefore, the thresholds and their structure reflect the model's chromatic sensitivity rather than the wording of the prompt.

\end{document}